\documentclass[acmtog,nonacm]{acmart}
\setcopyright{none}
\newcommand{\paperimage}[3]{%
  \includegraphics[width=#1]{#2}%
  \Description{#3}}
\begin{document}
\title[SmallVoro]{SmallVoro: Allocating Angular Detail in Power Foam}
\author{Tianyu Xiong}
\additionalaffiliation{\institution{Omchor}}
\affiliation{
  \department{School of Computer Science}
  \institution{Northwestern Polytechnical University}
  \city{Xi'an}
  \country{China}}
\begin{abstract}
In the Power Foam models we study, a surface cell stores directional color at eight detail sites. Even when nearby sites see almost constant color, a fixed-width dictionary representation stores direction and color indices for every lobe. SmallVoro allocates angular resolution once per cell according to the visible error from reducing its support. Each site keeps its own response around a shared parent color, and a one-lobe site needs no direction index. A tile rasterizer reads the packed labels, evaluates site colors and blends them at the surface hit. On 11 trained Power Foam scenes, the standalone models are 20.05--21.94 times smaller than the original checkpoints at a mean held-out PSNR cost of 0.31\,dB. With fixed geometry and a common 5\% file-size cap, SmallVoro gains 3.33\,dB over eight-lobe product quantization and 0.66\,dB over a uniform two-lobe quantizer. When each SmallVoro file must fit within its two-lobe counterpart's actual bytes, it gains 0.32\,dB on average. Median savings are 10.0\% in live tensors and 1.6\% in resident process memory. A separate comparison matches eight-lobe quantization to SmallVoro within 0.1\,dB on both validation and test views for four scenes. On those four, eight-lobe quantization uses 1.65--2.00 times the live model memory and 1.09--1.19 times the resident process memory. Across all scenes, median rendering throughput reaches 93\% of the original Power Foam viewer.
\end{abstract}
\begin{teaserfigure}
\centering\paperimage{\textwidth}{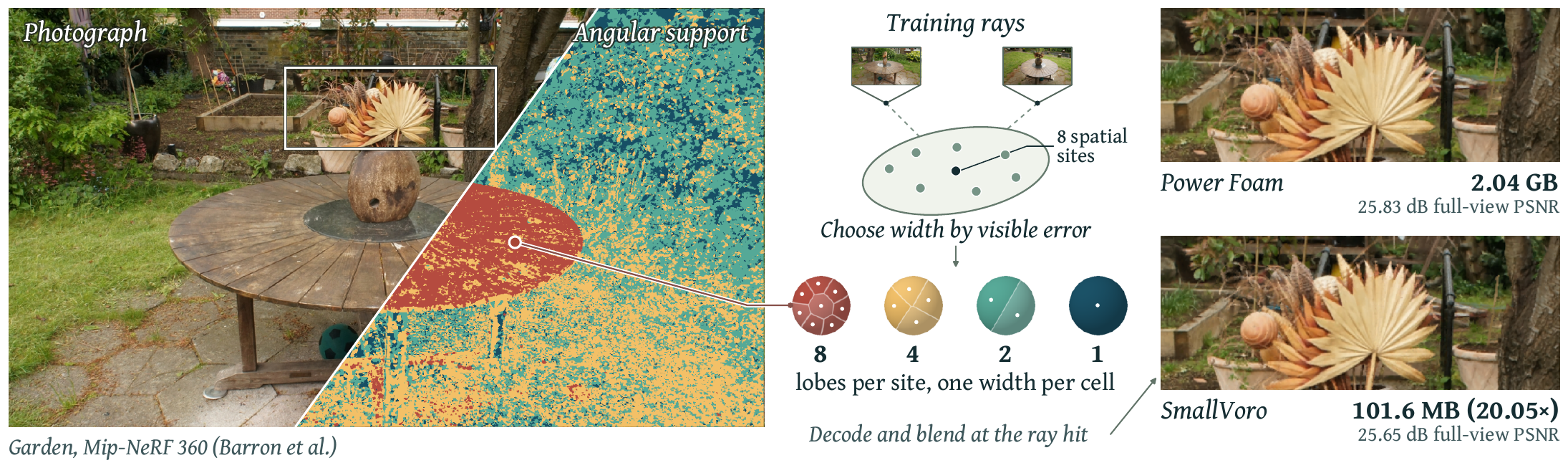}{A Garden photograph is split diagonally with a map of angular support. Training rays guide the choice of angular width shared by the eight spatial sites in each cell. Matching crops of the dried leaves compare Power Foam and SmallVoro. The Garden checkpoint shrinks from 2.04 GB to 101.6 MB. Full-view PSNR changes from 25.83 to 25.65 dB.}
\caption{The Garden photograph and its angular support map show how SmallVoro allocates one, two, four, or eight lobes per detail site. The matched crops show the same region rendered by Power Foam and SmallVoro. Across 11 scenes (338 held-out views), checkpoint compression ranges from 20.05 to 21.94$\times$, with a mean PSNR decrease of 0.31~dB. Photograph from Mip-NeRF 360~\cite{mip360}.}
\label{fig:teaser}
\end{teaserfigure}
\maketitle
\section{Introduction}
Power Foam gives a small patch of surface two kinds of resolution. In our source checkpoints, eight detail sites on the patch describe how its height and color vary with position. At each site, eight more samples describe how color varies with viewing direction~\cite{powerfoam}. The direction and color arrays alone occupy 86.4--90.5\% of the original checkpoint bytes across our 11 scenes. A patch can need all eight spatial samples to draw a sharp texture edge even if the edge looks the same from every training view. Storing eight directional samples at every one of those sites spends memory on variation that the views may scarcely constrain.

A dictionary can reduce the cost of storing these samples by sharing directions and colors among many sites. The number of index lookups, however, still grows with the product of spatial and directional resolution. In the eight-by-eight example, separate direction and color dictionaries require 128 indices per cell. Shrinking either book reduces the bits in each index and restricts the choices available to every cell, including those that depend on precise directions.

SmallVoro varies the number of indices a cell receives. We fit candidate angular functions to the rays that contributed to training images and assign one width to all eight sites of a cell. This choice preserves spatial resolution while making the site's address calculable from its parent. Normalized spherical interpolation gives two further simplifications. A single lobe has weight one at every viewing direction, and a constant RGB offset can be stored once for the parent and added after angular interpolation. These properties allow the renderer to evaluate each site's own function directly from packed labels. The per-site color clamp still precedes interpolation across the surface.

We convert existing Power Foam checkpoints, as illustrated for Garden in Fig.~\ref{fig:teaser}. With coded geometry frozen, we compare reduced angular support, fixed-width quantization and geometry-generated dictionaries. We then refine local detail for the final release. We measure resident GPU memory and time both a shared rasterizer and the original viewer. Among the 11 scenes, Kitchen retains the largest PSNR loss after refinement (Table~\ref{tab:scenes}).

\section{Related work}
\paragraph{Directional appearance on explicit geometry}
Radiant Foam renders a scene by traversing Voronoi cells~\cite{radfoam}. Power Foam bounds the cells, giving them a finite rasterization footprint, and places view-dependent texture sites on their oriented surfaces~\cite{powerfoam}. The underlying spherical Voronoi representation models directional appearance with learnable sites on the sphere and normalized angular weights~\cite{spherical}. Other recent work studies the approximation and evaluation costs of alternative directional kernels~\cite{beyond}. FlashVoro~\cite{relatedfoam} Morton-orders cells and packs a fixed eight-lobe record into 66 directional bytes per site, down from 112 in its original rendering layout. We use its scene-wide shading routine in the staged comparison. SmallVoro varies the lobe count by parent and addresses each site's labels directly during tile rendering.

\paragraph{Compression and angular resolution}
Vector-quantized radiance fields share feature vectors across grid locations~\cite{vqrf}. For explicit Gaussian scenes~\cite{gs}, CompGS shares parameter vectors and encodes their indices~\cite{compgs}, while \citet{reduced} vary spherical harmonic degree per Gaussian and quantize attributes. \citet{adaptiveSH} use visibility, geometric coverage and observed color variation to choose the degree of individual Gaussians. \citet{gram} fit and allocate harmonic coefficients under an observation-weighted Gram metric. Both the use of camera evidence and the allocation of directional capacity thus have precedents. In a foam, each parent owns several spatial samples, each angular mixture has movable centers, and its lobe order is arbitrary. We exploit those facts by fitting subsets of centers, pricing a single width across a parent, and dropping every direction index of constant sites. Comparisons with uniform reduced widths and with several dictionary designs in the same foam connect the memory difference to these choices.

\section{SmallVoro}
\label{sec:method}

\begin{figure*}[t]
  \centering
  \paperimage{\textwidth}{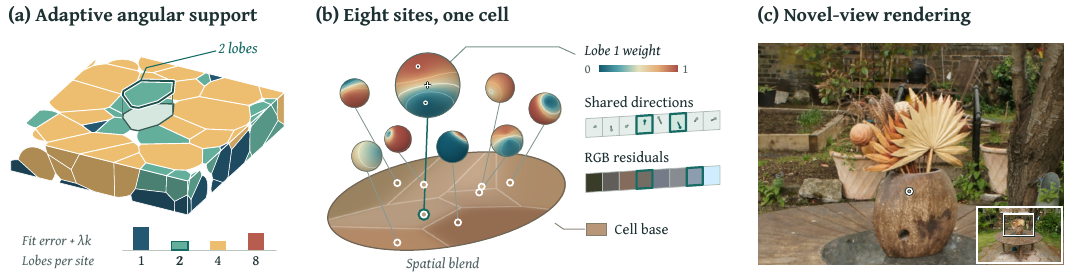}{A Garden power cell is lifted from a cutaway. Its fitting cost is lowest at two lobes per site. Eight spheres show how the first lobe's weight changes with viewing direction at each site. Two pairs of highlighted dictionary entries belong to the enlarged site. The disk blends the eight site colors. A ring locates the cell center on the vase in the rendered view.}
  \caption{SmallVoro on the Garden scene.
(a) The cutaway shows power cells from the decoded checkpoint, colored by lobes per site. The bars show the measured fitting error plus $\lambda k$ for the lifted cell. Two lobes minimize this cost under the scene's chosen $\lambda$.
(b) Each sphere shows one site's first-lobe weight over viewing direction. The second weight is its complement. The spheres are lifted above their site coordinates for visibility. On the enlarged sphere, the dots mark the two indexed directions and the cross marks the viewing direction. The outlines highlight this site's codebook entries. A shared cell base and the weighted RGB residuals give each site's color. The disk shows their spatial blend for the held-out camera, with equal-weight boundaries between neighboring sites.
(c) The ring marks the cell center projected into the Garden rendering. The inset locates the crop in the full view~\cite{mip360}.}
  \label{fig:method-overview}
\end{figure*}

A Power Foam checkpoint partitions space into bounded power cells and assigns an angular color function to each detail site on a cell's local disk~\cite{powerfoam}. In our source models, each parent cell contains eight detail sites with eight spherical Voronoi lobes per site. Thus a parent stores 64 pairs of three-component direction and RGB vectors. SmallVoro retains the eight spatial samples and varies the angular resolution across parents. All sites in one parent share a lobe count and a base color. Each site keeps its own directional function through indices into scene-wide dictionaries. Figure~\ref{fig:method-overview} follows one Garden cell from the choice of two lobes per site to its location in a held-out view.

\subsection{Angular functions and support allocation}
Let $k_c\in\{1,2,4,8\}$ be the number of lobes at each site of parent $c$. The direction label for lobe $l$ at site $s$ selects a vector $a_l$ from a shared dictionary. Its orientation and length specify a spherical site and the falloff of its influence. For the unit direction $d$ from the camera center to the detail site's position on the disk, the angular weights are
\begin{equation}
  q_l(d)=-\lVert a_l\rVert_2\,\lVert d-\widehat a_l\rVert_2,
  \qquad
  p_l(d)=\frac{\exp q_l(d)}{\sum_{m=1}^{k_c}\exp q_m(d)}.
  \label{eq:sv-weights}
\end{equation}
Each lobe has a separate label $j_l$ for a residual vector $R_{j_l}$, and a single label per parent specifies its base vector $B_c$. The in-cone site color is
\begin{equation}
  f_{cs}(d)=\left[\tfrac12\mathbf{1}+ B_c+
        \sum_{l=1}^{k_c}p_l(d)R_{j_l}\right]_+ ,
  \label{eq:sv-color}
\end{equation}
where the positive part acts on each channel. The renderer uses the source's neutral gray outside the camera cone. At $k_c=1$ the angular weight is identically one, so the archive stores only the residual label at each site. The other widths retain independent direction and color indices for each lobe.

We score reduced functions along observed training rays to estimate the distortion from assigning fewer lobes to a cell. For up to 128 evenly spaced training cameras we record each visible site's shaded RGB and its footprint weight. This weight is the derivative of the summed red image channel with respect to that site's red color, so it counts contributions after spatial blending, opacity and occlusion. We exclude the 12 validation cameras from these fits. Sites with negligible observed weight receive 12 synthetic directions sampled on the sphere, with total prior weight 0.01.

\begin{figure*}[t]
  \centering
  \paperimage{.93\textwidth}{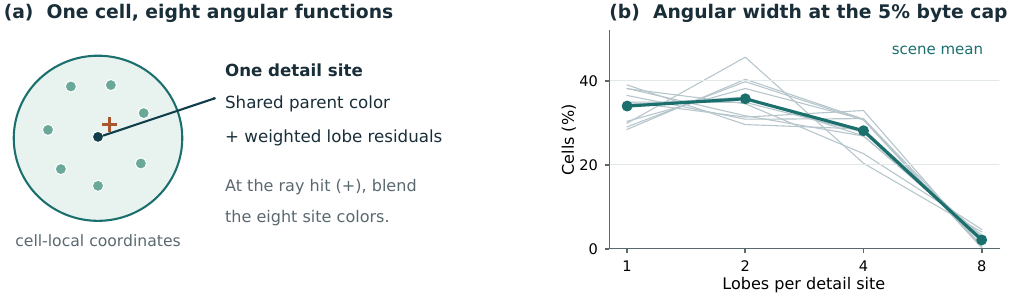}{Left: a disk contains eight sites and a ray hit. A callout identifies the parent color and weighted lobe residuals at one site. Right: a line plot of the fraction of parents assigned one, two, four, or eight lobes per site. Most cells use one to four lobes.}
\caption{A parent cell shares angular width and base color across its eight sites (left). The renderer shades the sites for the current camera and interpolates their colors at the ray hit. At a 5\% archive budget (right), the thin lines show the measured width distributions for the 11 scenes and the dark line shows their unweighted mean. Depending on the scene, 28--39\% of parents use one lobe per site and store no direction indices.}
  \label{fig:method}
\end{figure*}

For each site we rank source lobes by their effect on observed radiance. If the current lobe mixture is $m=\sum_l p_l v_l$, removing lobe $l$ changes the pre-clamp color by $p_l(m-v_l)/(1-p_l)$. We accumulate the squared change with the footprint weights, flooring the denominator at 0.01 and capping its ratio with $p_l$ at 20. At each candidate width we keep the highest-ranked axes and solve a weighted least-squares problem for their colors, regularized toward the source colors with ridge coefficient $\max(10^{-7},0.002 W/k)$ for observation mass $W$ and candidate width $k$. A single lobe takes the observed mean color, while the full-width candidate retains the source coefficients. Let $E_c(k)$ denote the sum of the resulting quadratic RGB fitting errors over the eight sites, computed before the output clamp and weighted by observed visibility. The sphere prior stabilizes the color estimates, and the observed-to-total weight ratio discounts its contribution to the allocation score. This local error proxy compares the fitted pre-clamp prediction with cached shaded RGB. Image-space squared error also depends on cross terms between site errors at the same pixel. The proxy omits those terms and the effect of the output clamp during width selection. We choose
\begin{equation}
  k_c(\lambda)=\arg\min_{k\in\{1,2,4,8\}}
     \bigl(E_c(k)+\lambda k\bigr)
  \label{eq:allocate}
\end{equation}
by bisection on a shared $\lambda$ until the sum of selected widths fits the requested budget. All parents have eight sites, so a budget on mean parent width also bounds the mean number of lobes per site. At the primary operating point this target is 2.35. Figure~\ref{fig:method} shows the resulting width distributions across the 11 scenes. This width constraint is a proxy for storage. We enforce the file cap separately by measuring the serialized geometry, dictionaries, indices and container.

\subsection{Codebooks and calibration}
We initialize the parent base color from the footprint-weighted mean radiance of its eight sites, after subtracting the half-gray offset. Weighted $k$-means fits three scene-wide dictionaries for parent bases, lobe colors relative to the \emph{quantized} base, and the retained nonconstant axis vectors. Each dictionary entry stores three half-precision components. Using the decoded parent base in the color fit makes its quantization error available to the residual. We then score neighboring axis labels on observed directions, refit colors with the resulting angular weights, and update residual and base indices. A parent keeps the proposed label changes when its measured, clamped RGB error does not increase.

The 5\% fit tests six direction/color bit pairs, $(14,10)$, $(12,12)$, $(10,12)$, $(8,8)$, $(6,6)$ and $(4,4)$, with 12-bit parent labels. We select the feasible ray-calibrated archive with the best PSNR on the 12 validation cameras. For that bit pair we fine-tune per-lobe RGB against the training images for 2,500 Adam steps, using mean squared RGB error plus 0.02 times mean absolute error, then requantize. The image-fit archive replaces its input if it satisfies the byte cap and preserves or improves validation PSNR. All these comparisons use the same quantized geometry. The final 5\% release permits 512 further image updates to the dictionaries and local site coordinates. Each tangential coordinate can move by at most $0.10$ parent radii, and height by $0.05$. We resnap to the geometry codebooks, evaluate displacement fractions of $0,0.25,0.5,0.75,1$, and retain the best feasible validation candidate, including the frozen input. Parent centers, radii, frames and densities remain fixed during these updates.

\subsection{Storage and rendering}
We sort parents in Morton order and quantize each center to 16 bits per axis within blocks of 256 parents. A parent stores a 32-bit quaternion code, half-precision radius and density, and three 7-bit scalar indices per site for its local coordinates and height. Overlapping decoded spheres regenerate the neighbor lists. The disk archive encodes lobe permutation symmetry by sorting each site's axis labels, moving their residual labels together, and storing successive axis differences. The runtime restores random-access bit-packed labels. Two stream prefixes and three width masks per 32 parents locate each site's lobe data with population counts. Before book and block overhead, a cell with $S$ sites requires $S k_c$ color labels, $S k_c\,\mathbf{1}_{k_c>1}$ direction labels, and one base label. At mean width 2.35 the representation uses about 29\% as many color labels as a fixed eight-lobe product quantizer. Its direction stream is shorter still because constant sites omit their directions.

For $b_r$-bit colors, $b_a$-bit directions and $b_0$-bit parent labels, the corresponding bit-packed payload per cell is
\begin{equation}
  b_0 + S k_c \left(b_r + b_a\,\mathbf{1}_{k_c>1}\right).
  \label{eq:label-bits}
\end{equation}
This count excludes prefix tables, padding, codebooks and on-disk stream compression. The allocation in Eq.~\eqref{eq:allocate} prices a width of one conservatively because it gives that width no extra credit for dropping the axis stream.

The tile renderer reads the labels when rays encounter a cell. For each surviving tile--cell pair it decodes the eight local sites and evaluates Eq.~\eqref{eq:sv-color} once per site. For a ray position $x$ expressed in the parent's radius-normalized local frame, site $s$ receives spatial weight $w_s=\exp(-10\lVert x-(0,u_s,v_s)\rVert_2^2)$. These weights first interpolate heights for surface clipping. Re-evaluated at the clipped near point, they blend the eight site colors as $\sum_s w_s f_{cs}/\max(10^{-20},\sum_s w_s)$. Density and segment length then determine opacity for front-to-back compositing. The site colors live in tile-local memory. This arrangement avoids a per-camera array of shaded colors for all scene sites while preserving the positive-part operation before spatial interpolation.
\section{Evaluation}
\label{sec:results}

\paragraph{Scenes and measurements}
We converted all 11 available full Power Foam checkpoints on three benchmarks. These cover seven Mip-NeRF 360 scenes~\cite{mip360} (Bicycle, Bonsai, Counter, Garden, Kitchen, Room and Stump), DrJohnson and Playroom from Deep Blending~\cite{deepblending}, and Train and Truck from Tanks and Temples~\cite{tnt}. Flowers and Treehill lacked source checkpoints. Each fit used the same 12 validation cameras for its scene, drawn from the source training split and withheld from the image updates during compression. We selected the deployable model by validation PSNR and scored the original test cameras at their native evaluation resolution. Across 338 test images, our full-model renderer reproduced each source checkpoint's reported PSNR, SSIM~\cite{ssim} and VGG-LPIPS~\cite{lpips} to four decimal places. Following the source evaluator, we compute PSNR in dB for each color channel and average channels within an image. We then average views within a scene and give each scene equal weight. The primary appearance fits use codebook seed 71 and a fixed training-camera order (seed 527).

\paragraph{Comparisons}
We evaluated the original eight-lobe model, our two- and four-lobe conversions with uniformly sized FP16 appearance records (Power Foam-Small), and several approaches to sharing appearance on the same coded geometry. The whole-function baselines store 256 or 4,096 entries and assign functions by their parameters or sampled appearance. We also evaluate normal-aligned and geometry-generated dictionaries. The conventional product-VQ baseline retains the source support and encodes directions and absolute colors in separate tables. Its initial grid uses direction/color bit pairs of 4/4, 6/5, 7/7, 10/10 and 14/14. An adaptive search can add up to four pairs near the target PSNR and three lower-rate pairs to cover tighter memory limits. The dictionary fits and SmallVoro use the same image-calibration allowance of 2,500 updates. We first hold geometry fixed and then apply bounded detail refinement to both models selected under the 5\% checkpoint cap.

\begin{table*}[t]
\caption{Held-out reconstruction from existing full checkpoints. Each entry is an arithmetic mean across all 11 scenes. Archive size is normalized to the corresponding original before averaging. Live GPU tensor memory is measured after warmup in the shared direct renderer. Whole-function dictionaries in this table have 4,096 entries.}
\label{tab:recon}
\centering
\begin{tabular}{lrrrrr}
\toprule
Representation & Archive (\% of full) $\downarrow$ & Live tensors (MiB) $\downarrow$ & PSNR (dB) $\uparrow$ & SSIM $\uparrow$ & LPIPS $\downarrow$ \\
\midrule
Full Power Foam & 100.00 & 1343.4 & 27.53 & 0.828 & 0.288 \\
Power Foam-Small, 2 lobes & 10.98 & 236.0 & 26.56 & 0.800 & 0.318 \\
Power Foam-Small, 4 lobes & 19.84 & 386.1 & 27.40 & 0.823 & 0.294 \\
\midrule
Parameter VQ & 2.50 & 99.0 & 21.19 & 0.541 & 0.544 \\
World-space function VQ & 2.56 & 99.0 & 24.89 & 0.745 & 0.392 \\
Normal-aligned dictionary & 2.62 & 99.0 & 24.32 & 0.723 & 0.411 \\
Geometry-generated dictionary & 2.73 & 99.3 & 23.26 & 0.690 & 0.433 \\
Product VQ, 4+4 bits & 4.65 & 137.1 & 23.82 & 0.718 & 0.448 \\
Product VQ, 14+14 bits & 13.82 & 262.1 & 27.43 & 0.822 & 0.296 \\
\midrule
Two-lobe product VQ, frozen & 4.70 & 126.1 & 26.49 & 0.800 & 0.320 \\
SmallVoro, frozen & 4.86 & 128.4 & 27.15 & 0.817 & 0.305 \\
\midrule
Product VQ, refined (5\% cap) & 4.66 & 137.1 & 24.53 & 0.736 & 0.426 \\
SmallVoro, refined (5\% cap) & 4.86 & 128.4 & 27.22 & 0.818 & 0.304 \\
\bottomrule
\end{tabular}

\end{table*}

\begin{figure*}[t]
\centering
\paperimage{\linewidth}{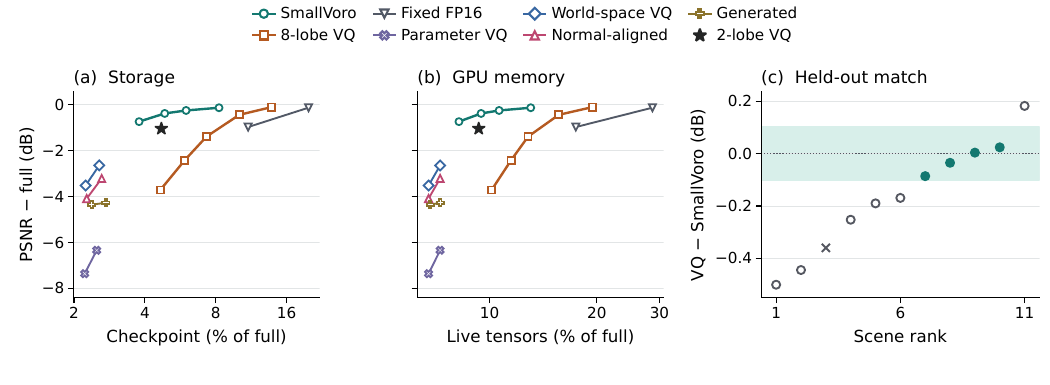}{Two rate--distortion plots show SmallVoro retaining higher PSNR at low storage and tensor-memory use. The third panel plots the eleven test differences in rank order, with four points inside the shaded tolerance band.}
\caption{Frozen-geometry comparisons. (a,b) Each marker averages one configuration over the same 11 scenes, using actual serialized bytes or live tensors relative to each full model. The vertical coordinate is the PSNR difference from full Power Foam. Lines join measured settings within a family. Stars mark the uniform two-lobe quantizer selected under the 5\% cap. (c) For each scene, we seek product VQ within $\pm0.1$\,dB of 5\% SmallVoro on validation. Scenes are ranked by the held-out difference. Four match on both splits (filled points). Six match only on validation (open circles). The cross is the closest validation candidate on the remaining scene.}
\label{fig:rates}
\end{figure*}

\begin{table}[tbp]
\caption{Scene-wise PSNR (dB). $\Delta$ subtracts full Power Foam from frozen or refined SmallVoro. Size is the refined file as a percentage of full. $\delta$ subtracts frozen SmallVoro from the eight-lobe VQ candidate in the quality-matching study. Bold scenes match within 0.1\,dB on both splits. Playroom shows the nearest validation candidate.}
\label{tab:scenes}
\centering\begin{tabular}{lrrrrrr}
\toprule
Scene & Full & Frozen & Final & Size & Val. & Test \\
 & (dB) & $\Delta$ & $\Delta$ & (\%) & $\delta$ & $\delta$ \\
\midrule
\textbf{Bicycle} & 24.07 & -0.06 & -0.06 & 4.80 & +0.04 & +0.02 \\
Bonsai & 33.23 & -0.79 & -0.58 & 4.96 & +0.09 & -0.17 \\
Counter & 29.60 & -0.84 & -0.72 & 4.94 & -0.08 & -0.50 \\
\textbf{Garden} & 26.82 & -0.19 & -0.19 & 4.99 & +0.03 & -0.03 \\
Kitchen & 31.24 & -1.06 & -0.85 & 4.98 & +0.03 & -0.25 \\
\textbf{Room} & 31.10 & -0.45 & -0.33 & 4.81 & +0.02 & -0.09 \\
Stump & 25.30 & +0.02 & +0.02 & 4.79 & -0.06 & -0.19 \\
\midrule
DrJohnson & 28.47 & -0.11 & -0.11 & 4.95 & -0.01 & -0.44 \\
Playroom & 28.26 & -0.23 & -0.16 & 4.83 & +0.15 & -0.36 \\
\midrule
Train & 20.45 & -0.32 & -0.32 & 4.56 & +0.01 & +0.18 \\
\textbf{Truck} & 24.25 & -0.13 & -0.13 & 4.84 & +0.00 & +0.00 \\
\bottomrule
\end{tabular}
\end{table}

\subsection{Reconstruction under a byte budget}
The refined models occupy 4.56--4.99\% of the original file size (Table~\ref{tab:scenes}). Mean PSNR falls by 0.311\,dB (between-scene standard deviation 0.285\,dB), SSIM by 0.0103, and LPIPS increases by 0.0152 (Table~\ref{tab:recon}). The PSNR change ranges from $+0.025$\,dB on Stump to $-0.849$\,dB on Kitchen. The four-lobe model preserves more of the original quality, at 19.84\% of the original bytes. Whole-function dictionaries achieve smaller files than SmallVoro at the tested codebook sizes, with lower mean PSNR.

At a common 5\% byte cap, frozen SmallVoro has higher held-out PSNR than the validation-selected product-VQ model on every scene. The paired gains range from 1.49 to 6.55\,dB and average 3.33\,dB. Repeating the selection under the live-tensor ceiling of each scene's SmallVoro winner gives a 4.49\,dB mean gain. These are comparisons under an upper bound. Each family can leave memory unused between its measured rates. After bounded refinement of both releases, the mean advantage at the byte cap is 2.68\,dB. Figure~\ref{fig:rates}a,b shows how conventional VQ approaches full-model PSNR as more bits become available.

\begin{table*}[t]
\caption{Frozen-geometry comparison with uniform two-lobe VQ. The first two groups share a 5\% cap on total source bytes. Bits gives the direction and color index widths. MiB measures live model tensors; PSNR is in dB. The last group selects the best validation-scoring SmallVoro archive that fits within the \emph{actual} two-lobe file size. File and live memory are percentages of that scene's two-lobe model, and $\Delta$PSNR subtracts its test PSNR from SmallVoro's.}
\label{tab:uniform}
\centering\setlength{\tabcolsep}{3.5pt}
\begin{tabular}{@{}lrrrrrrrrrrr@{}}
\toprule
& \multicolumn{4}{c}{Fixed two-lobe VQ} & \multicolumn{4}{c}{SmallVoro at 5\% cap} & \multicolumn{3}{c}{SmallVoro within VQ bytes} \\
\cmidrule(lr){2-5}\cmidrule(lr){6-9}\cmidrule(l){10-12}
Scene & Bits & File (bytes) & MiB & PSNR & Bits & File (bytes) & MiB & PSNR & File (\%) & Live (\%) & $\Delta$PSNR \\
\midrule
Bicycle & 14+12 & 98,242,546 & 178.2 & 23.39 & 14+10 & 98,736,086 & 178.6 & 24.02 & 77.6 & 87.1 & +0.50 \\
Bonsai & 14+12 & 41,916,628 & 74.9 & 30.82 & 14+10 & 42,389,295 & 75.6 & 32.44 & 77.8 & 84.6 & +0.73 \\
Counter & 12+12 & 40,085,356 & 78.5 & 27.52 & 14+10 & 42,500,647 & 81.3 & 28.76 & 81.5 & 88.1 & +0.47 \\
Garden & 10+12 & 90,075,509 & 150.3 & 25.83 & 14+10 & 101,567,191 & 161.0 & 26.63 & 87.9 & 92.0 & +0.44 \\
Kitchen & 12+12 & 40,190,785 & 74.6 & 29.06 & 14+10 & 42,692,045 & 77.4 & 30.17 & 83.1 & 90.3 & +0.22 \\
Room & 14+12 & 41,712,341 & 71.0 & 30.27 & 10+12 & 40,960,324 & 69.5 & 30.66 & 98.2 & 97.9 & +0.39 \\
Stump & 14+12 & 97,250,135 & 173.3 & 25.02 & 14+10 & 98,290,526 & 173.7 & 25.32 & 78.1 & 86.8 & +0.24 \\
\midrule
DrJohnson & 14+12 & 41,788,774 & 84.6 & 28.15 & 14+10 & 42,839,950 & 85.3 & 28.36 & 79.0 & 86.9 & +0.13 \\
Playroom & 14+12 & 41,667,777 & 70.6 & 27.97 & 10+12 & 40,985,784 & 69.2 & 28.04 & 98.4 & 97.9 & +0.06 \\
\midrule
Train & 12+12 & 92,207,772 & 248.0 & 19.49 & 14+10 & 97,217,674 & 252.6 & 20.13 & 81.1 & 92.3 & +0.30 \\
Truck & 12+12 & 94,124,448 & 183.1 & 23.87 & 14+10 & 99,939,613 & 188.0 & 24.12 & 81.8 & 90.0 & +0.08 \\
\bottomrule
\end{tabular}
\end{table*}

\paragraph{A quantized two-lobe control}
A uniform two-lobe quantizer can spend more bits per index than eight-lobe VQ. It stores two direction labels and two absolute RGB labels per site, and uses the same coded geometry, rays and image-update allowance as SmallVoro. We tested eight bit pairs, including two higher-precision choices than the primary search. After a Bonsai pilot, we selected Kitchen, Playroom and Truck before seeing their control results, then evaluated every remaining source scene. At the common 5\% cap, frozen SmallVoro improves PSNR, SSIM and LPIPS on all 11 scenes (Tables~\ref{tab:recon} and~\ref{tab:uniform}). The mean PSNR gain is 0.661\,dB, ranging from 0.062\,dB on Playroom to 1.624\,dB on Bonsai. Actual file sizes average 4.86\% of source bytes for SmallVoro and 4.70\% for the two-lobe model. SmallVoro uses more live tensor bytes on nine scenes at this operating point.

\paragraph{Comparison at or below the two-lobe file size}
We next set each scene's ceiling to its actual two-lobe VQ file length. Among the previously fitted 4, 5, 7.5 and 10\% SmallVoro operating points, we selected the highest validation PSNR that fit. Every scene has an eligible archive: nine use the 4\% fit and two retain the 5\% fit. These archives use 1.6--22.4\% fewer bytes than their two-lobe counterparts and gain 0.062--0.730\,dB on held-out views (mean 0.324\,dB). Live model tensors are 2.1--15.4\% smaller (median 10.0\%). SSIM improves on all 11 scenes; LPIPS improves on seven. This comparison uses measured models and leaves unused bytes between adjacent operating points.

\paragraph{Memory at matched quality}
For each scene we also sought a conventional product-VQ model within $\pm0.1$\,dB of frozen 5\% SmallVoro on validation. We selected the qualifying VQ model with the lowest live tensor memory and checked the same tolerance on test views. Ten scenes matched on validation and four on both splits (Bicycle, Garden, Room and Truck, Fig.~\ref{fig:rates}c). On these four, product VQ used $1.65$--$2.00\times$ the live tensor bytes and $1.09$--$1.19\times$ the resident process VRAM of SmallVoro. The smaller process ratios reflect memory shared by both rendering paths, including the CUDA context. Both models use identical encoded geometry. The product representation spends more bytes on the direction and RGB index streams because it assigns eight pairs per detail site. On DrJohnson, validation differed by only $-0.008$\,dB, but the held-out product-VQ model scored $0.445$\,dB below SmallVoro. We exclude that scene and the other unconfirmed pairs from the matched-quality memory claim.

\subsection{Geometry, fitting and rendering}
\paragraph{Geometry and appearance}
To isolate the source of image error, we rendered full SV appearance with full-precision and coded geometry in a common cell order. Geometry coding alone changes mean PSNR by $-0.010$\,dB. Replacing full appearance with frozen SmallVoro changes it by a further $-0.367$\,dB. Local detail refinement recovers 0.066\,dB on average. Sparse COLMAP~\cite{colmap} tracks give mean absolute relative depth errors of 0.02386 for both original and refined models. Their mean unoriented normal errors are $33.596^\circ$ and $33.597^\circ$, respectively, against planes fit to 16 nearby sparse points. Valid depth covers 99.997\% of in-frame track observations and identifiable local planes cover 64.7\%. These sparse measurements leave geometry in untracked regions unevaluated.

\paragraph{Fitting memory}
On an NVIDIA RTX PRO 6000 Blackwell Workstation Edition, we sample per-process GPU memory with NVML every 10\,ms, summing processes within each fit. The checkpoint-to-release peak is the maximum over import, geometry preparation, required shared visibility and support construction, appearance fitting, and detail refinement. It excludes the research sweeps and separate test-view scoring. Across the 11 scenes this peak ranges from 2.32 to 4.61\,GiB for SmallVoro and 4.04 to 8.85\,GiB for the selected 5\%-cap product-VQ release. Across the 11 scenes, the median sum of wall times for import, geometry encoding, the 5\% angular fit including its bit search, and detail refinement was 10.3 minutes. This counts the measured job durations with available caches and excludes separate held-out scoring, the other rate studies and queue waits. The compression figures start from an existing checkpoint. Original training peaks for the exact source checkpoints are available on the four Deep Blending and Tanks and Temples scenes, where the 30,000-step trainer reached 23.32--26.29\,GiB.

\paragraph{Separate from-scratch experiment}
Two additional runs measure how much of the training peak survives angular compression. Starting from sparse reconstruction and images, a trainer with a four-lobe mean allocates two, four or eight lobes per cell during growth. We export its checkpoint through the compression pipeline and measure the larger of the 30,000-step training peak and the subsequent cold-export peak. On Bonsai and Garden the peaks are 21.83 and 24.01\,GiB, versus 23.48 and 25.91\,GiB for paired full training runs. The final archives reach 32.59 and 26.65\,dB, versus 33.20 and 26.84\,dB for their full references. These independent runs use different source weights from the 11-checkpoint comparison. Joint scene training dominates their end-to-end memory cost.

\paragraph{Inference}
We timed five synchronized sweeps over all test cameras after five warmup views and rejected timing runs with concurrent GPU compute processes. Across-scene median resident process VRAM is 0.80\,GiB for refined SmallVoro, 1.48\,GiB for full Power Foam in the same direct renderer, and 2.44\,GiB for the original viewer. The corresponding cold peaks, from model initialization through the final timed render, are 0.94, 1.63 and 2.83\,GiB. SmallVoro renders faster than full Power Foam in the shared direct renderer on all 11 scenes (median paired FPS ratio $1.23\times$). Against the original viewer, it is faster on three scenes and the median paired ratio is $0.93\times$.

For the achieved-byte comparison in Table~\ref{tab:uniform}, we reloaded the two selected archives in fresh processes on each scene. We alternated which model ran first across scenes and checked for other compute processes throughout initialization and rendering. All 22 runs passed on the first attempt. The median SmallVoro-to-two-lobe ratio is 0.900 for live tensor bytes, 0.984 for NVML resident process memory, 0.988 for the cold peak and 1.010 for FPS. Resident memory falls by 6--20\,MiB on ten scenes and rises by 8\,MiB on Kitchen. Thus the representation saves tensor bytes throughout this comparison, while the effect on whole-process memory is modest. The workstation also serves desktop graphics clients.

\paragraph{Support allocation}
On Bonsai and Garden, we varied two choices in a factorial experiment. Each cell kept its fitted width or received a shuffled assignment. Its colors were stored in absolute or parent-relative form. Shuffling preserves the exact width histogram. At the 5\% cap, averaging over the two color choices, assigning widths to the selected cells improves PSNR by 2.23 and 0.99\,dB, respectively. Parent-relative colors provide smaller mean gains of 0.073 and 0.041\,dB across width assignments. These comparisons identify the spatial allocation of angular support as the larger effect on the two development scenes. Starting from the selected bit pair, optimizing labels on source rays and then colors on images raises Bonsai from 31.58 to 32.10 to 32.44\,dB and Garden from 26.42 to 26.58 to 26.63\,dB. On Bonsai, scoring the candidate widths after the output clamp changes 36,773 parent assignments and raises the frozen result by 0.064\,dB. The other scenes use the pre-clamp proxy.

\begin{table}[tbp]
\caption{Changes in codebook initialization at fixed bit widths. Each entry is frozen SmallVoro minus uniform two-lobe VQ test PSNR in dB. Seed 71 is the original fit. The scene, retained widths, observed rays, validation set and image-update order are fixed across seeds within an arm.}
\label{tab:seeds}
\centering\begin{tabular}{lrrr}
\toprule
Scene & Seed 71 & Seed 43 & Seed 44 \\
\midrule
Kitchen & +1.113 & +1.103 & +1.101 \\
Playroom & +0.062 & +0.023 & +0.015 \\
Truck & +0.251 & +0.265 & +0.255 \\
\bottomrule
\end{tabular}
\end{table}

\paragraph{Variation across codebook fits}
We repeated both frozen fits on Kitchen, Playroom and Truck with two new codebook seeds. The seed changes the sample of training vectors used to fit each book and its initial centers. For each scene and method we fixed the index precision chosen at seed 71 and retained the same 2,500 image updates, camera order and 5\% cap. All 12 new fits preserved the requested precision and byte cap. The test PSNR gains over uniform VQ span 1.101--1.113\,dB on Kitchen, 0.015--0.062\,dB on Playroom and 0.251--0.265\,dB on Truck (Table~\ref{tab:seeds}). The three fits agree on the ordering within each scene. On Playroom, the margin is small relative to its variation across initializations.

\paragraph{Intermediate memory and tile work}
In a paired renderer experiment using the same refined archives, the staged path computes a full buffer of site colors per view. Packed evaluation removes 45.8\,MiB of logical intermediate writes per frame on Bonsai and 109.9\,MiB on Garden. It reduces live tensors from 169.9 to 75.6\,MiB and from 389.0 to 161.0\,MiB, respectively. On these scenes, staged evaluation is faster (227 versus 171 FPS and 193 versus 150 FPS). Direct decoding exchanges temporary storage for repeated color evaluation across intersecting tiles. The logical write counts quantify the eliminated buffer. Physical DRAM counters also include activity from desktop graphics contexts on this workstation.

\section{Discussion and conclusion}
The eight-lobe product quantizer assigns eight direction labels to every site, including nearly view-independent patches. Reducing the width everywhere leaves more bits per label and nearly closes the PSNR gap on Playroom. Choosing the width per parent also lets a patch with strongly directional color keep four or eight lobes. The shuffled-width control tests this explanation directly: it keeps the distribution of widths and changes which cells receive them. On both development scenes this costs more PSNR than changing from parent-relative to absolute color.

Rendering speed depends on where the renderer expands the compact representation. Caching all shaded sites writes an intermediate for the whole scene, but amortizes each site's color evaluation across tiles. Decoding in tiles reduces temporary storage and may repeat work. Our results favor tile-local decoding for resident memory. The faster staged timings on the two measured scenes and the native viewer comparison argue for treating throughput as a separate design constraint.

The visibility weights come from the training cameras. A narrow reflection seen from an unobserved direction can therefore receive little influence when the converter chooses a cell's width. Kitchen and Counter exhibit the largest held-out PSNR losses, but these measurements alone cannot attribute their errors to reflections. The main comparison uses one source checkpoint per static scene and one GPU. We repeat the codebook fit on three scenes while holding the image-update order fixed. The geometric evidence comes from sparse tracks. A denser geometric reference and paths traversing view directions absent from training would test two remaining limits of the representation. Within the measured views, allocating angular support per cell is an effective way to fit an entire Power Foam scene into five percent of its original checkpoint.

\paragraph{Use of generative AI}
OpenAI Codex (GPT-6) generated and revised manuscript drafts, wrote analysis and figure scripts, assisted with implementation, and produced internal simulated reviews. Image measurements use the benchmark cameras and the evaluated renderers.
\apptocmd{\thebibliography}{\interlinepenalty=10000}{}{}
\bibliographystyle{ACM-Reference-Format}
\bibliography{references}
\end{document}